%% file: iclr2027_conference.tex
\documentclass{article} % For LaTeX2e
\usepackage{iclr2027_conference,times}

\input{math_commands.tex}

\usepackage{hyperref}
\usepackage{url}

\usepackage{cleveref}
\usepackage{graphicx}
\usepackage{todonotes}
\usepackage{caption}
\usepackage{booktabs}
\usepackage{wrapfig}
\usepackage{amsmath}
\usepackage{placeins}
\hypersetup{hidelinks}

\title{FlashLVSM: A Constant-Time View-Synthesis Transformer}

\author{
\textnormal{Younggeun Lee}$^{1,*}$ \quad
\textnormal{Byeonghyeon Lee}$^{2,*}$ \quad
\textnormal{Seungtae Nam}$^{2}$ \quad
\textnormal{Seungryong Lee}$^{1}$ \\
\textnormal{Jungwoo Kim}$^{2}$ \quad
\textnormal{Woonho Ko}$^{2}$ \quad
\textnormal{Solgil Oh}$^{3}$ \quad
\textnormal{Jiaolong Yang}$^{4}$ \quad
\textnormal{Eunbyung Park}$^{2,\dagger}$ \\[0.5em]
\textnormal{
$^{1}$Sungkyunkwan University \quad
$^{2}$Yonsei University
} \\
\textnormal{
$^{3}$CJ 4DPLEX \quad
$^{4}$Microsoft Research
} \\[0.5em]
}

\begin{document}

\iclrfinalcopy
\maketitle
\begingroup
\renewcommand{\thefootnote}{}
\footnotetext{$^{*}$Equal contribution. \quad $^{\dagger}$Corresponding author.}
\endgroup

\begin{abstract}
Latent scene representations have emerged as a promising alternative for novel view synthesis, encoding multi-view observations into learned features without relying on predefined geometric primitives or rendering operations. Despite their promise, realizing them with modern neural architectures, such as transformers, often incurs substantial rendering cost. As the number and resolution of source views increase, every target token repeatedly attends to a growing set of source tokens through a deep neural renderer, causing the rendering cost to grow rapidly. We present \textit{FlashLVSM}, a constant-time view-synthesis transformer co-designed around four complementary principles. A richer, more 3D-expressive latent representation enables us to use a lightweight decoder without sacrificing rendering quality. We independently encode spatially coherent groups of source views and select the most relevant group for each target, improving both encoding efficiency and rendering quality in many-view settings. Target-aware token pruning further reduces the number of source tokens, while mixed-precision inference accelerates the remaining decoder computation. Together, these designs keep the computational cost of the neural renderer independent of the number of source views after group retrieval. \textit{FlashLVSM} renders 256$\times$256 images at 188 FPS on a single consumer-grade GPU, maintaining its speed from 32 to 256 input views, and is over 100$\times$ faster than LagerNVS at 256 views. Despite these computational savings, \textit{FlashLVSM} consistently outperforms LagerNVS in rendering quality, achieving up to 7.84~dB higher PSNR.

\medskip
\noindent Project page: \url{https://younggeun-l.github.io/flashlvsm/}

\end{abstract}

\section{Introduction}
\label{sec:introduction}

Recent advances in novel view synthesis have shown that multi-view observations can be encoded into learned latent scene representations and directly rendered into novel views with minimal 3D inductive bias~\citep{sajjadi2022srt, jin2025lvsm}. Unlike Neural Radiance Fields~\citep{mildenhall2020nerf} and 3D Gaussian Splatting~\citep{kerbl20233dgs}, which rely on predefined rendering operations such as volume rendering and rasterization, respectively, latent representations learn how to organize and render scene information directly from data, offering a promising alternative for feed-forward novel view synthesis. Modern view-synthesis network architectures, such as transformers, realize this idea by representing the scene as a set of source tokens and rendering each novel view through target-conditioned attention. Specifically, each target token repeatedly attends to the source tokens across decoder layers, allowing it to progressively retrieve and refine the scene information most relevant to the target view. With minimal inductive bias, this formulation scales naturally with large-scale training data and generalizes well across diverse scenes, making it a strong foundation for feed-forward view synthesis.

Despite this promise, rendering speed falls far below real-time rates as the number and resolution of input views increase. Recent view-synthesis transformers~\citep{szymanowicz2026lagernvs} pair a powerful but heavy 3D foundation model~\citep{wang2025vggt} as the encoder with a comparatively lightweight decoder, so that rendering stays fast once the scene has been encoded. The decoder, however, still performs dense cross-attention between the target tokens and every source token, and rendering cost quickly becomes prohibitive. At 256 views of 1K-resolution images with a patch size of 14, the source token sequence exceeds one million tokens, and the decoder repeatedly attends over it for every view it renders, at a cost well beyond what a real-time application can afford. Moreover, the decoder itself is not negligible, typically consisting of multiple transformer layers that repeatedly perform attention and feed-forward computation for each novel view. This is considerably more expensive than conventional rendering pipelines based on explicit scene representations, such as meshes or 3D Gaussians, where novel views can be rendered efficiently without repeatedly evaluating a deep neural decoder. Long source token sequences and substantial decoder depth therefore compound the per-view rendering cost, posing a major obstacle to scalable, real-time view synthesis.

We first ask whether all source tokens are necessary to render a novel view. In a dense capture of a large scene, each camera observes only a fraction of the scene, and many source views have limited or no overlap with a given target view. Even among overlapping views, neighboring cameras often capture similar content, introducing substantial redundancy across source tokens. Dense cross-attention therefore spends much of its computation on tokens that are either irrelevant to the target or redundant with other observations. These observations suggest that rendering can be made substantially more efficient by selectively accessing source information relevant to each target view.

A straightforward approach to reducing such redundancy is to compress the source observations into a fixed set of learnable scene tokens and render novel views from this compact representation. However, this compression is inherently target-agnostic, as the encoder must determine which information to preserve before the target camera is known. Different target views may require different geometric and appearance details, and information discarded during compression cannot be recovered at rendering time. This introduces a trade-off between representation compactness and reconstruction quality. Indeed, previous studies have reported lower rendering quality when using compressed scene tokens compared with the full set of source tokens~\citep{jin2025lvsm, szymanowicz2026lagernvs}.

A related challenge arises during source encoding. Jointly encoding an increasing number of source views incurs substantial computational and memory costs due to cross-view attention. Moreover, models trained with a limited number of source views may encounter a significant distribution shift when applied to hundreds of views simultaneously, potentially degrading reconstruction quality despite the availability of additional observations. This motivates organizing source views into spatially local groups that can be encoded independently while retaining their representations for target-dependent retrieval.

\begin{figure}[t]
    \centering
    \includegraphics[width=1.0\linewidth]{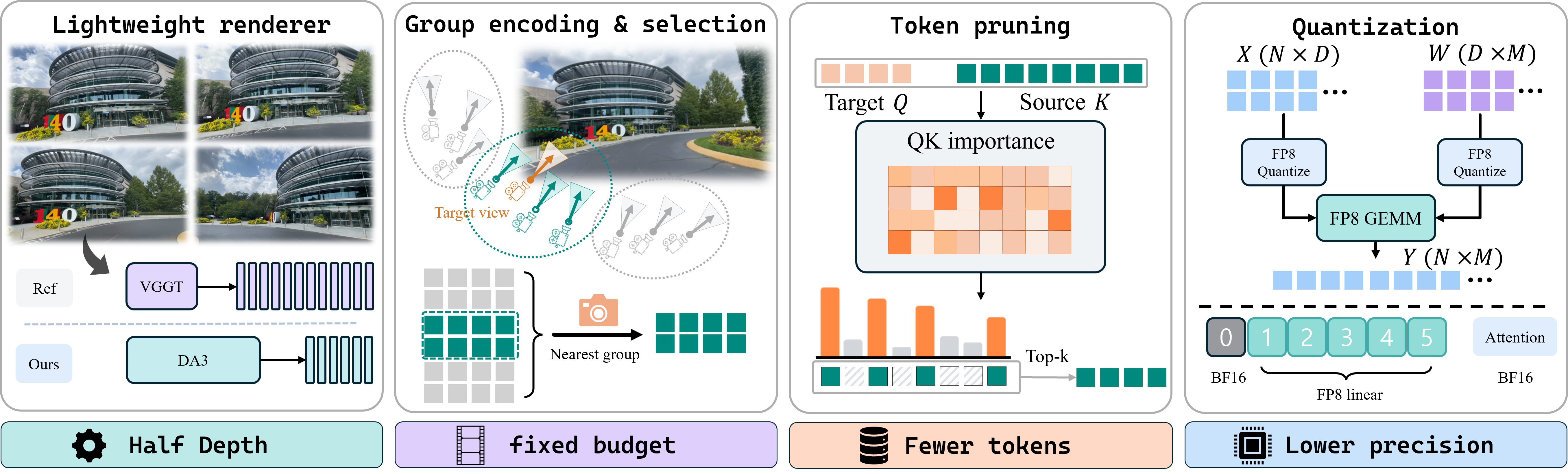}
    \caption{
    Overview of \textit{FlashLVSM}. From left to right, (1) a DA3 encoder paired with a lightweight 6-block renderer, (2) grouped source encoding and target-aware group selection, (3) target-aware token pruning based on query--key relevance, and (4) mixed-precision FP8 inference with the first renderer block and attention operations retained in BF16. These components reduce renderer depth, the number of source views and tokens processed per target, and numerical precision.
    }
    \label{fig:main_architecture}
    \vspace{-4mm}
\end{figure}

In this work, we propose \textit{FlashLVSM} (\cref{fig:main_architecture}), a constant-time view-synthesis transformer that renders each target view using a fixed budget of source tokens. Our key insight is that rendering a target view requires only a small subset of the available source information. We therefore organize source views into spatially local groups and encode each group independently. Given a target camera, we first retrieve the most relevant group based on camera geometry and then select informative source tokens within that group using target-dependent attention scores. This hierarchical selection allows the model to retain all encoded source features while restricting each rendering operation to a fixed source-token budget. Furthermore, limiting cross-view attention to fixed-size groups enables the neural encoding cost to scale linearly with the number of source views. For a fixed resolution and token budget, the computational cost of the neural renderer is independent of the total number of source views after group retrieval, while source encoding, storage, and group scoring remain input-dependent.

We also revisit the depth of the neural renderer itself. Rendering involves a trade-off between the expressiveness of the scene representation and the complexity of the renderer. A richer scene representation can reduce the amount of geometric and appearance information that the renderer must recover through neural computation. We empirically find that replacing the VGGT encoder with Depth Anything 3 allows us to halve the renderer depth while maintaining rendering quality. Finally, we accelerate the remaining renderer computation through sensitivity-aware mixed-precision inference.

\textit{FlashLVSM} maintains approximately 188 FPS as the number of input views increases from 32 to 256, whereas the throughput of LagerNVS falls from 13.4 to 1.7 FPS. At 256 input views, our method requires only $1/110$ of the renderer FLOPs and $1/17$ of the peak rendering memory of LagerNVS. Meanwhile, reconstruction quality improves from 27.21~dB at 32 views to 30.42~dB at 256 views without additional training, whereas jointly encoding all views leads to quality degradation beyond 64 views. Grouped encoding further enables efficient scene preparation by restricting cross-view attention to fixed-size groups. These results demonstrate that \textit{FlashLVSM} benefits from additional source observations while maintaining nearly constant rendering throughput, resulting in an increasingly large speed advantage over dense rendering.

\section{Related Work}
\label{sec:related_work}

\paragraph{Generalizable novel view synthesis.}
Generalizable novel view synthesis methods train a network across many scenes to infer a renderable scene representation in a single forward pass. Geometry-aware methods predict a radiance field~\citep{yu2021pixelnerf, wang2021ibrnet, chen2021mvsnerf, johari2022geonerf, xu2024murf, hong2024lrm} or a set of 3D Gaussians~\citep{charatan2024pixelsplat, chen2024mvsplat, xu2025depthsplat, zhang2024gslrm, ye2025noposplat, jiang2025anysplat, ye2026yonosplat, hong2025pf3plat, kang2026mvp, ziwen2025longlrm, zhao2026erayzer} and render it through a fixed, hand-designed model such as volume rendering or rasterization. This representation provides a strong inductive bias but bounds rendering quality by the accuracy of the geometry it encodes. Geometry-free methods instead encode appearance, and optionally camera information, into source tokens without assuming any 3D structure~\citep{sajjadi2022srt, sajjadi2023rust, jin2025lvsm, jiang2025rayzer}. A transformer then renders each target view by attending from the target rays to the source tokens, learning both the retrieval of relevant content and its blending into pixels. With minimal 3D inductive bias, these models scale favorably with data and compute~\citep{jin2025lvsm, kim2026svsm, szymanowicz2026lagernvs}. However, since the network itself is the renderer, every target view requires a transformer pass, and rendering remains slow.

\paragraph{Efficient view-synthesis transformers.}
View-synthesis transformers differ in how they represent the source views at render time. Decoder-only models process source and target tokens jointly at every layer and can achieve high reconstruction fidelity~\citep{jin2025lvsm}. However, they reprocess all source tokens for every rendered view, and the cost grows quadratically with the number of input views. Compressive models instead encode the source views once into a fixed-size latent representation, such as learnable scene tokens~\citep{sajjadi2022srt, jin2025lvsm} or fast weights~\citep{zhang2026lact}. 
These approaches reduce recurring rendering cost by using a compact scene representation, introducing a trade-off between representation size and reconstruction quality.
Recent works bridge the two designs by encoding the source views once without compression and reusing them across all target views~\citep{jia2026efficient-lvsm, kim2026svsm, szymanowicz2026lagernvs}. Their decoders, however, still attend to every source token, and rendering cost grows linearly with the number of input views. CLiFT~\citep{Wang2025CLiFT} retrieves a target-specific subset of tokens from a compressed scene representation. Our approach independently encodes spatially local groups of source views and retains all encoded source tokens. For each target view, hierarchical selection at the group and token levels restricts the renderer to a fixed source-token budget, independently of the total source sequence length.

\paragraph{Token reduction for vision transformers.}
Reducing the number of tokens is a well-studied route to efficient transformers. Vision transformers prune tokens by learned or attention-based importance~\citep{rao2021dynamicvit, liang2022evit} or merge them by similarity~\citep{bolya2023tome}. Similar strategies have recently accelerated multi-view geometry transformers, where global attention over hundreds of frames dominates runtime, through token merging guided by similarity, geometry, or confidence~\citep{shen2025fastvggt, wang2026httm, shu2026litevggt, chen2026come} and block-sparse global attention~\citep{wang2026fastervggt}. These methods, however, reduce tokens independently of any downstream query, so all outputs share a single reduced set. In novel view synthesis, the source tokens that matter depend on the target view itself. We therefore leave the stored source tokens intact and let the decoder read only a target-relevant subset of them, selected independently for each target view. We first restrict the candidates to a spatially local group of source views using camera geometry, then retrieve the tokens most relevant to the target within that group.

\vspace{-2mm}

\section{Method}
\vspace{-2mm}
\subsection{Preliminaries}
We first describe the dense encoder--decoder framework for novel view synthesis. Given source images $\mathcal{I}_s$ and their camera parameters $\mathcal{C}_s$, a pretrained multi-view encoder $E$ jointly produces source tokens, while a ray embedding $\phi$ maps the target camera's Pl\"ucker ray grid $\mathcal{R}_t$ to the target tokens:
\begin{equation}
    S = E(\mathcal{I}_s, \mathcal{C}_s),
    \qquad
    X_t = \phi(\mathcal{R}_t).
\end{equation}
Cross-view interactions allow the tokens of each source view to incorporate information from other views. These target-independent features are encoded once and cached for subsequent rendering.
A transformer decoder $R$, referred to as the renderer, processes source and target tokens using bidirectional cross-attention and maps the final target features to RGB patches to produce the target image $\hat{I}_t = R(S, X_t)$. Although source encoding is shared across target views, the renderer is executed for every target, with its computational cost growing with the source token count. This motivates reducing both renderer depth and the source tokens processed for each target.

\begin{wrapfigure}{r}{0.48\linewidth}
    \centering
    \includegraphics[width=\linewidth]{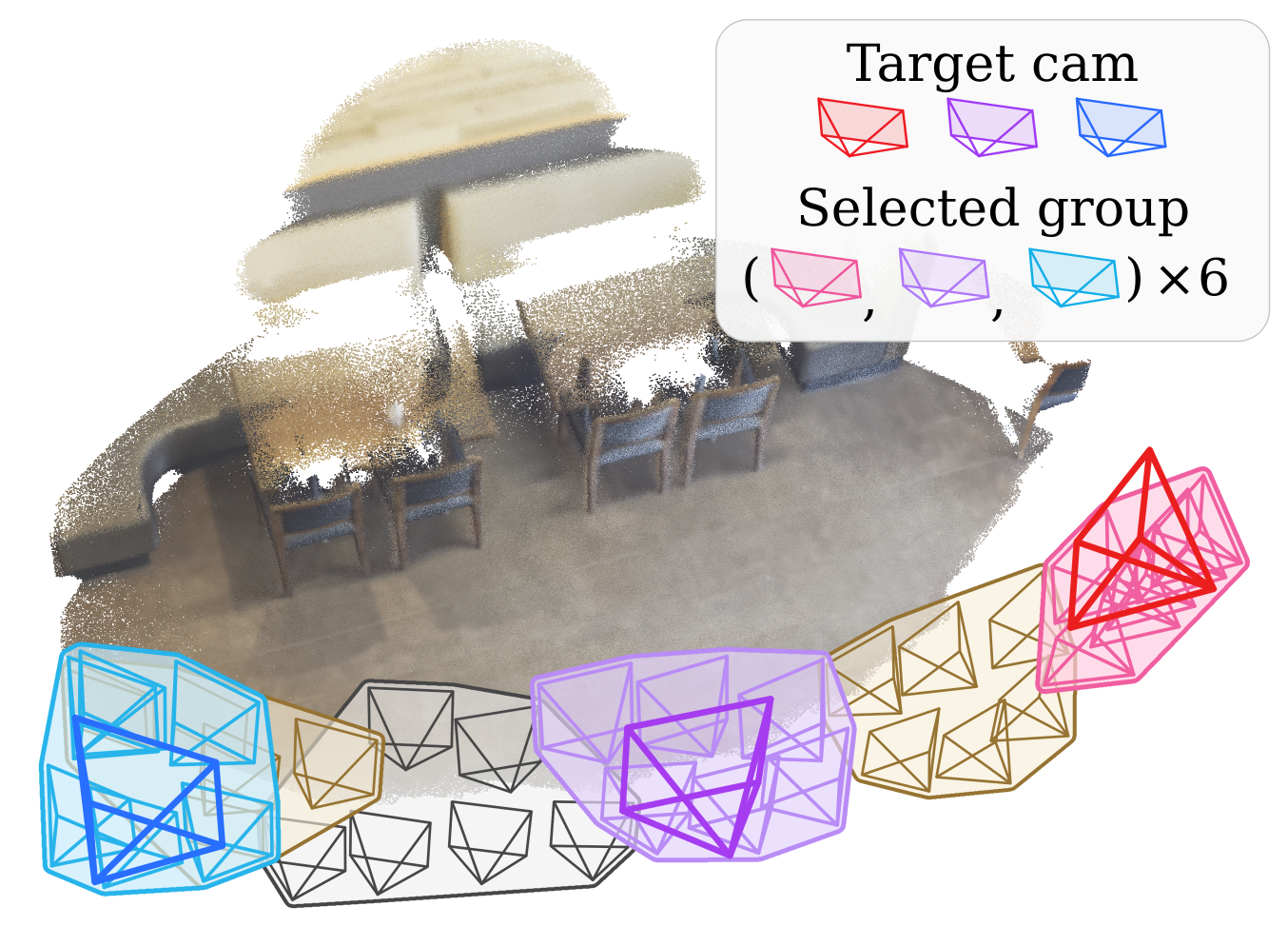}
    \caption{Target-aware group selection. Source views are partitioned into spatially local groups (outlined); each target camera reads only its nearest group (colored).}
    \label{fig:group_select}
    \vspace{-0.5cm}
\end{wrapfigure}

\subsection{Richer 3D Representations, Lighter Decoder}

Rendering involves an inherent trade-off between the expressiveness of the scene representation and the complexity of the renderer. Explicit representations such as meshes or 3D Gaussians encode much of the scene geometry and appearance in a rendering-ready form, allowing novel views to be produced with lightweight rendering operations. In contrast, when the scene representation is less structured or expressive, the renderer must recover the missing scene information through neural computation, requiring a deeper rendering network. From this perspective, a deep decoder is not necessarily intrinsic to transformer-based view synthesis; rather, part of its capacity may compensate for limitations of the underlying scene representation.

Motivated by this observation, we build our model upon a richer 3D scene representation from a recent powerful 3D foundation model, Depth Anything 3 (DA3)~\citep{lin2025depth} and pair it with a lightweight transformer renderer. Compared with the 12-block renderer of LagerNVS~\citep{szymanowicz2026lagernvs}, our model achieves comparable rendering quality with only six renderer blocks. This trade-off is particularly favorable for efficient novel view synthesis: the source views are encoded once during scene preparation and cached for reuse across target views, whereas the renderer is executed for every target view.

\begin{figure}[t]
    \centering
    \includegraphics[width=1.0\linewidth]{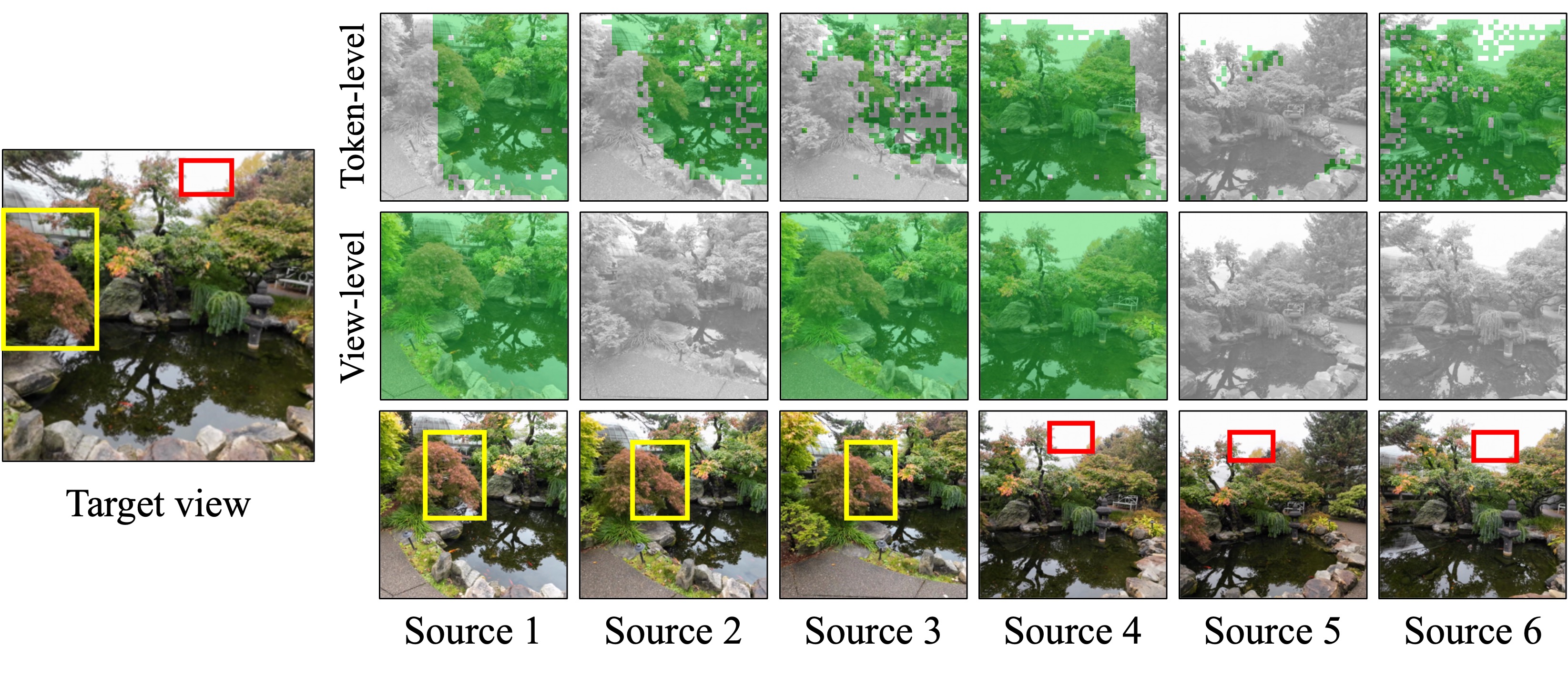}
    \vspace{-8mm}
    \caption{
    Comparison of the proposed token-level and view-level pruning under the same token budget. Top: token-level pruning; middle: view-level pruning; bottom: source views, with boxes marking the regions corresponding to the target. Green and gray denote retained and pruned source tokens, respectively. Token-level pruning allocates the token budget to target-relevant regions across multiple source views, whereas view-level pruning retains or discards entire views.
    }
    \label{fig:vis_mask}
    \vspace{-4mm}
\end{figure}

\subsection{Grouped Source Encoding and Selection}
\label{sec:grouped_encoding}

\paragraph{Spatial grouping.}
We partition $N$ source views into $G=\lceil N/K \rceil$ spatially local groups of capacity $K$ based on their camera centers (\cref{fig:group_select}). We initialize group centers using farthest-point sampling and refine them through balanced spatial clustering with capacity-constrained assignments. Each source view is assigned to exactly one group, and any remaining slots are filled by repeating nearby views. We use $K=6$, the maximum number of source views used during training at $256\times256$. Further details are provided in \cref{sec:grouped_details}.

\paragraph{Independent source encoding.}
Each group is independently normalized and encoded using the same pretrained multi-view encoder. Specifically, we transform the cameras of each group into a local coordinate system and apply the same pose normalization used during training. For group $\mathcal{G}_g$, the cached source representation is given by
\begin{equation}
    S_g = E(\mathcal{I}_{\mathcal{G}_g},
    \widetilde{\mathcal{C}}_{\mathcal{G}_g}).
\end{equation}
Here $\widetilde{\mathcal{C}}_{\mathcal{G}_g}$
denotes the camera parameters normalized within group $g$. We cache $S_g$ for reuse across target views. Restricting cross-view attention to fixed-size groups allows neural encoding computation to scale linearly with the number of source views while keeping the number of jointly encoded views within the training regime.

\paragraph{Target-aware group selection.}
Let $\mathbf{c}_t$ and $\mathbf{c}_s$ denote the target and source camera centers in the original scene coordinate system, respectively. We select the group with the smallest mean distance to the target camera:
\begin{equation}
g^*(t) =
\arg\min_g
\frac{1}{K}
\sum_{s \in \mathcal{G}_g}
\|\mathbf{c}_t-\mathbf{c}_s\|_2.
\end{equation}
We transform the target camera pose into the normalized coordinate system of the selected group and construct the corresponding Pl\"ucker ray embeddings. Only the source tokens from the selected
group are passed to the renderer. 

\paragraph{Computational cost.}
With $M$ tokens per view, dense cross-view attention costs $O(N^2M^2)$. Grouping reduces the neural encoding cost of cross-view attention to $O(\lceil N/K\rceil K^2M^2)$, which is linear in $N$ for fixed $K$ and $M$. Spatial clustering is performed once during scene preparation. Feature storage and per-target group scoring scale linearly with $N$. After retrieval, the renderer receives exactly $KM$ source tokens, making its computational cost independent of $N$.

\subsection{Target-view-dependent Source Token Pruning}
\label{sec:v_s}
Target-aware group selection restricts rendering to a spatially relevant subset of source views. However, even within the selected group, individual source tokens contribute differently to the target view. We therefore perform fine-grained token pruning based on their relevance to the current target.

Since the pre-softmax query-key (QK) logit reflects the relevance between a target query and a source token, we use the target-to-source QK relevance to estimate source-token importance. Using the query and key projections of block $l$, for each target query $n$ and source token $i$, we compute
\begin{equation}
\ell_{n,i} = \sum_{h=1}^{H} \frac{q_{h,n}^{\top}k_{h,i}}{\sqrt{D}},
\label{eq:qk_relevance}
\end{equation}
where $H$ is the number of attention heads and $D$ is the dimension of each head. Here, $q_{h,n}\in\mathbb{R}^{D}$ denotes the $n$-th target query of head $h$, and $k_{h,i}\in\mathbb{R}^{D}$ denotes the key of source token $i$. We normalize the relevance over the source-token dimension for each query and accumulate it across all queries:
\begin{equation}
p_{n,i} = \frac{\exp(\ell_{n,i})}{\sum_{j=1}^{N_s}\exp(\ell_{n,j})}, \qquad a_i = \sum_{n=1}^{N_t} p_{n,i},
\label{eq:qk_importance}
\end{equation}
where $N_t$ is the number of non-register target tokens, and $N_s$ is the number of source tokens in the selected group. The per-query softmax makes source tokens compete for each target query, and the summation aggregates the relevance of each source token across all non-register target tokens of the current view. We use the resulting score $a_i$ as the source-token importance for pruning. Based on this importance score, we retain the top-$\lfloor pN_s \rfloor$ source tokens, where $p \in (0,1]$ denotes the token-keeping ratio. Blocks preceding block $l$ operate on all source tokens of the selected group, while block $l$ and all subsequent blocks operate on the reduced token set.

\Cref{fig:vis_mask} qualitatively compares token-level and view-level pruning under the same token budget. Token-level pruning preferentially retains target-relevant regions, such as the visible part of the red-leaved tree and the small sky region between trees, while discarding less informative regions within the same source views. In contrast, view-level pruning retains or discards entire views, potentially wasting computation on irrelevant content and removing useful observations, as illustrated by Sources 2 and 6. This comparison demonstrates how token-level pruning distributes a fixed budget across complementary regions from multiple source views.

\subsection{Mixed-Precision FP8 Rendering}
Token pruning reduces the source sequence length and, consequently, the cost of cross-attention. 
We further accelerate the remaining renderer computation through mixed-precision inference.
Specifically, we execute most linear layers in FP8 while retaining attention operations in BF16.
This design targets the matrix multiplications that contribute significantly to decoder computation while preserving higher precision for attention, where numerical stability is more sensitive.
Such mixed-precision execution is particularly well suited to modern GPU architectures, whose tensor cores provide dedicated support and higher throughput for low-precision matrix multiplication.

\noindent\textbf{FP8 quantization.}
We quantize the linear layers of the renderer using the FP8 E4M3 format, with dynamic per-token scaling for the input activations and static per-output-channel scaling for the weights. For a linear layer $y=xW^{\top}$, we choose scales that are constant along the shared input-feature dimension, allowing them to be applied outside the dot product. This preserves the standard FP8 matrix-multiplication structure while still allowing independent scaling across activation tokens and weight output channels. Compared with sharing a single scale across the entire tensor, this finer granularity allows each row to better utilize the E4M3 dynamic range. Weight scales are precomputed once from the fixed model weights and reused during inference, whereas activation scales are computed dynamically from each layer's runtime activations.

\noindent\textbf{Sensitivity-aware mixed precision.}
We observe that the first renderer block is much more sensitive to FP8 quantization than the later blocks. We therefore keep all linear layers in the first block in BF16 and quantize the linear layers in the remaining blocks to FP8. The first block directly consumes features from the source encoder, whereas subsequent blocks operate on representations that have already been processed by the renderer. An empirical analysis of this sensitivity-based precision choice is provided in \cref{sec:quant_sensitivity}.

\noindent\textbf{BF16 attention.}
We keep the attention operations in BF16. In our experiments, even sensitivity-aware mixed-precision FP8 attention slightly degrades rendering quality and yields only a marginal throughput gain at our target resolution. We attribute this partly to the overhead of quantizing the source key and value tensors, including amax reduction, scaling, and casting, which is incurred largely independently of the number of target queries, whereas the computational benefit of FP8 attention grows with the amount of target-query computation. We therefore retain BF16 attention in the final model and provide a detailed FP8 attention analysis in \cref{sec:fp8_attention}.

\section{Experimental Results}

\subsection{Implementation Details}
\noindent\textbf{Architectures and training.}
We compare LagerNVS~\citep{szymanowicz2026lagernvs} with a VGGT~\citep{wang2025vggt} encoder and a 12-block renderer against our DA3-Giant~\citep{lin2025depth} model with a 6-block renderer. Both renderers use a hidden dimension of 768 and 12 attention heads. The models at $256\times256$ and $512\times512$ use target patch sizes of 8 and 16, respectively. For source inputs, DA3 operates on $504\times504$ images and produces 1,296 source tokens per view, while VGGT runs on $518\times518$ images and produces 1,369 source tokens per view.
The 256-resolution models are trained for 100K iterations with trainable encoders, followed by 50K iterations of fine-tuning at $512\times 512$ resolution with the encoders frozen.

\noindent\textbf{Data and evaluation.}
We evaluate on the DL3DV test set~\citep{ling2024dl3dv}. We use the Long-LRM indices~\citep{ziwen2025longlrm} for 32, 64, and 128 source views and the MVP protocol~\citep{kang2026mvp} for 256 views. The evaluation covers 140 scenes for 32--128 views and 139 scenes for 256 views. We evaluate LaCT~\citep{zhang2026lact} on both distorted and undistorted images. Rendering throughput is measured on a single NVIDIA RTX 5090, including group retrieval and token gathering but excluding one-time source encoding.

\noindent\textbf{Grouping, pruning, and quantization.}
Source views are encoded in groups of $K=6$, and each target reads one group, independent of the number of input views $N$. Token pruning is applied immediately before block 2 (zero-based indexing), after the first two renderer blocks, with a keep ratio of $p=0.5$. The first two blocks therefore process $6\times1{,}296=7{,}776$ source tokens, while the remaining blocks process $3{,}888$, independently of $N$. We use BF16 by default. PQ denotes the combination of token pruning and mixed-precision FP8 inference.

\begin{table*}[t]
\caption{A strong encoder supports a lightweight renderer. Paired with DA3~\citep{lin2025depth}, our 6-block renderer matches the 12-block VGGT~\citep{wang2025vggt}-based LagerNVS~\citep{szymanowicz2026lagernvs}. Layers denotes renderer depth. $^{\dagger}$The 6-view results use the LagerNVS test indices; the 32- and 64-view results use the Long-LRM~\citep{ziwen2025longlrm} evaluation indices.}
\vspace{-3mm}
\label{tab:renderer_architecture}
\centering
\setlength{\tabcolsep}{6pt}
\renewcommand{\arraystretch}{1.1}
\resizebox{\textwidth}{!}{%
    \begin{tabular}{l|c|ccc|ccc|ccc}
    \bf Method &\bf  Layers
    & \multicolumn{3}{c|}{\bf \boldsymbol{$6^{\dagger}$} views}
    & \multicolumn{3}{c|}{\bf \textbf{32} views}
    & \multicolumn{3}{c}{\bf \textbf{64 views}} \\
    & & \bf PSNR $\uparrow$ & \bf SSIM $\uparrow$ &\bf  LPIPS $\downarrow$
      &\bf  PSNR $\uparrow$ &\bf  SSIM $\uparrow$ &\bf  LPIPS $\downarrow$
      &\bf  PSNR $\uparrow$ &\bf  SSIM $\uparrow$ &\bf  LPIPS $\downarrow$ \\
    \hline
    LagerNVS & 12
    & \textbf{29.46} & \textbf{0.906} & \textbf{0.068}
    & 26.06 & 0.828 & 0.105
    & 25.26 & 0.798 & 0.108 \\
    Ours (dense) & 6
    & 29.40 & 0.903 & 0.070
    & \textbf{26.68} & \textbf{0.844} & \textbf{0.103}
    & \textbf{26.73} & \textbf{0.840} & \textbf{0.097} \\
    \end{tabular}%
}
\vspace{-6mm}
\end{table*}

\begin{table*}[t]
\centering
\caption{
Feed-forward comparison on DL3DV at $256\times256$. $\ddagger$ denotes evaluation on undistorted images. FlashLVSM uses grouped encoding, token pruning, and FP8 quantization. GE: grouped encoding and selection; PQ: token pruning and FP8 quantization.
}
\label{tab:main_results}
\setlength{\tabcolsep}{3.5pt}
\renewcommand{\arraystretch}{1.12}
\resizebox{\textwidth}{!}{
\begin{tabular}{l cccc cccc cccc cccc}
\toprule
& \multicolumn{4}{c}{32 views}
& \multicolumn{4}{c}{64 views}
& \multicolumn{4}{c}{128 views}
& \multicolumn{4}{c}{256 views} \\
\cmidrule(lr){2-5}
\cmidrule(lr){6-9}
\cmidrule(lr){10-13}
\cmidrule(lr){14-17}

Method
& PSNR$\uparrow$ & SSIM$\uparrow$ & LPIPS$\downarrow$ & FPS$\uparrow$
& PSNR$\uparrow$ & SSIM$\uparrow$ & LPIPS$\downarrow$ & FPS$\uparrow$
& PSNR$\uparrow$ & SSIM$\uparrow$ & LPIPS$\downarrow$ & FPS$\uparrow$
& PSNR$\uparrow$ & SSIM$\uparrow$ & LPIPS$\downarrow$ & FPS$\uparrow$ \\
\midrule

LagerNVS
& 26.06 & 0.828 & 0.105 & 13.4
& 25.26 & 0.798 & 0.108 & 6.9
& 23.94 & 0.751 & 0.127 & 3.5
& 22.58 & 0.701 & 0.150 & 1.7 \\

LaCT
& 27.75 & 0.867 & 0.116 & 144
& 28.92 & 0.884 & 0.105 & 144
& 29.08 & 0.881 & 0.107 & 144
& 29.21 & 0.882 & 0.106 & 144 \\

LaCT$^{\ddagger}$
& \textbf{28.07} & 0.873 & 0.113 & 144
& \textbf{29.27} & 0.890 & 0.102 & 144
& 29.45 & 0.888 & 0.103 & 144
& 29.59 & 0.889 & 0.102 & 144 \\

\midrule

Ours w/o GE, PQ
& 26.68 & 0.844 & 0.103 & 31.5
& 26.73 & 0.840 & 0.097 & 15.9
& 25.82 & 0.806 & 0.110 & 8.1
& 23.53 & 0.737 & 0.137 & 4.0 \\

Ours w/o PQ
& 27.60 & \textbf{0.874} & \textbf{0.095} & 109
& 29.07 & \textbf{0.902} & \textbf{0.073} & 109
& \textbf{30.40} & \textbf{0.921} & \textbf{0.059} & 109
& \textbf{31.19} & \textbf{0.933} & \textbf{0.051} & 109 \\

Ours
& 27.21 & 0.866 & 0.100 & \textbf{188}
& 28.58 & 0.894 & 0.079 & \textbf{188}
& 29.78 & 0.913 & 0.065 & \textbf{188}
& 30.42 & 0.923 & 0.058 & \textbf{188} \\

\bottomrule
\end{tabular}
}
\vspace{-2mm}
\end{table*}

\begin{figure}[t]
    \centering
    \includegraphics[width=1.0\linewidth]{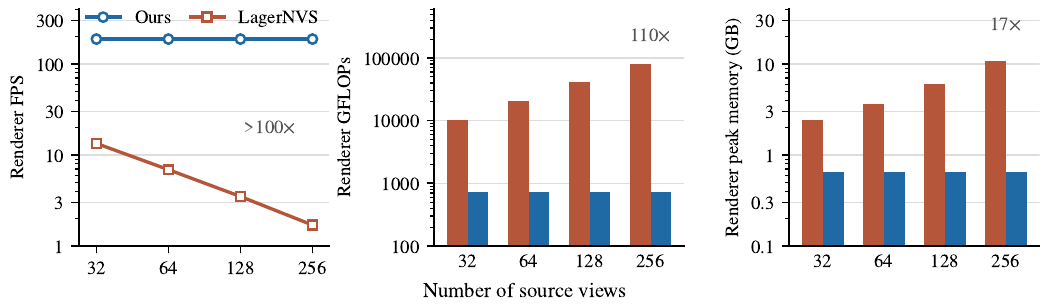}
    \vspace{-8mm}
    \caption{
    Scaling behavior with increasing numbers of source views. (Left): Renderer FPS. (Middle): Renderer GFLOPs. (Right): Renderer peak memory.  \textit{FlashLVSM} maintains nearly constant renderer FPS, GFLOPs, and peak memory, while LagerNVS becomes increasingly expensive as the input-view count grows. All vertical axes are logarithmic.
    }
    \label{fig:cost_comparison}
    \vspace{-2mm}
\end{figure}

\begin{table}[t]
\centering
\caption{Component ablation at 64 views. GE, Pr., and Qu. denote grouped encoding and selection, token pruning, and FP8 quantization, respectively. View equivalents indicate the number of source tokens after pruning, with 1,296 tokens per view.}
\label{tab:component_ablation}
\begin{tabular}{ccc|c|cccc}
\toprule
GE & Pr. & Qu. & View Equiv. & PSNR$\uparrow$ & SSIM$\uparrow$ & LPIPS$\downarrow$ & FPS$\uparrow$ \\
\midrule
           &            &            & 64 & 26.73 & 0.840 & 0.097 & 15.9 \\
\checkmark &            &            & 6  & 29.07 & 0.902 & 0.073 & 108.9 \\
\checkmark & \checkmark &            & 3  & 28.79 & 0.898 & 0.076 & 139.3 \\
\checkmark &            & \checkmark & 6  & 28.84 & 0.898 & 0.077 & 162.4 \\
\checkmark & \checkmark & \checkmark & 3  & 28.58 & 0.894 & 0.079 & 188.2 \\
\bottomrule
\end{tabular}
\end{table}

\begin{table}[t]
\centering

% ---------------------------------------------------------
% Left table: where to prune
% ---------------------------------------------------------
\begin{minipage}[t]{0.42\linewidth}
\centering
\captionof{table}{Effect of the pruning location with FP8 quantization (64 source views, grouped encoding, keep ratio 0.5).}
\vspace{-3mm}
\label{tab:pruning_block}

\small
\resizebox{\linewidth}{!}{%
\begin{tabular}{c|cccc}
Block $l$ & PSNR$\uparrow$ & SSIM$\uparrow$ & LPIPS$\downarrow$ & FPS$\uparrow$ \\
\midrule
0 & 23.46 & 0.758 & 0.158 & 222 \\
1 & 28.52 & 0.893 & 0.080 & 201 \\
2 & 28.58 & 0.894 & \textbf{0.079} & 188 \\
3 & \textbf{28.61} & \textbf{0.895} & \textbf{0.079} & 177 \\
\end{tabular}%
}
\end{minipage}
\hfill
%
% ---------------------------------------------------------
% Right table: how much to prune
% ---------------------------------------------------------
\begin{minipage}[t]{0.54\linewidth}
\centering
\captionof{table}{
Quality--efficiency trade-off with different source-token keep ratios with FP8 quantization (64 source views, grouped encoding, pruning before block 2).
}
\vspace{-3mm}
\label{tab:pruning_ratio}

\small
\resizebox{\linewidth}{!}{%
\begin{tabular}{c|c|cccc}
Keep Ratio $p$ & View Equiv. & PSNR$\uparrow$ & SSIM$\uparrow$ & LPIPS$\downarrow$ & FPS$\uparrow$ \\
\midrule
0.667 & 4 & \textbf{28.75} & \textbf{0.897} & \textbf{0.078} & 173 \\
0.500 & 3 & 28.58 & 0.894 & 0.079 & 188 \\
0.250 & 1.5 & 27.67 & 0.877 & 0.091 & 215 \\
\midrule
0.5 + Random mask & 3 & 25.39 & 0.822 & 0.132 & 194 \\
\end{tabular}%
}
\end{minipage}

\vspace{-2mm}

\end{table}

\vspace{-2mm}

\begin{figure}[b!]
    \centering
    \includegraphics[width=1.0\linewidth]{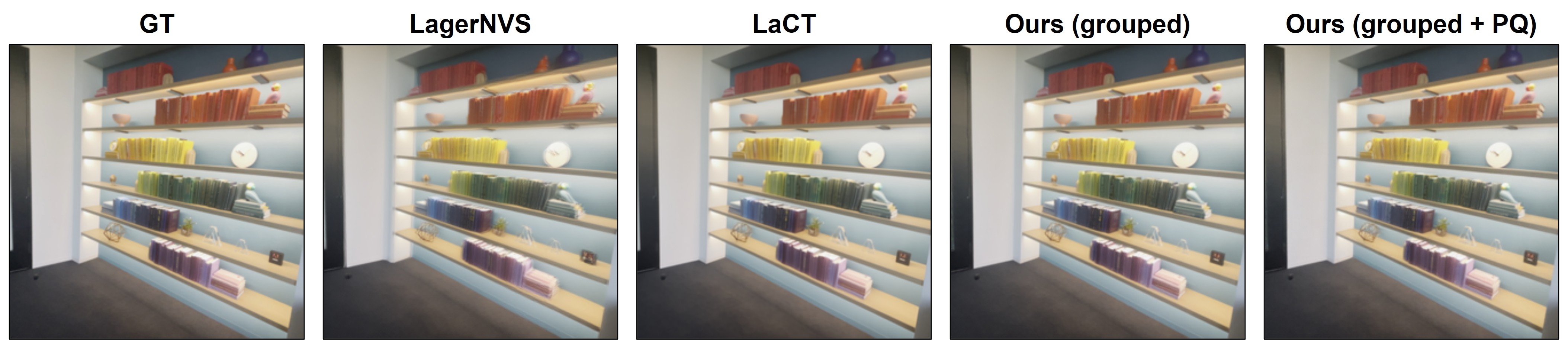}
    \vspace{-6mm}
    \caption{
    Qualitative comparison at 256×256 with 64 source views. From left to right: ground truth, LagerNVS, LaCT, ours with grouped encoding, and ours with pruning and FP8 quantization (PQ).
    }
    \label{fig:main_qualitative}
    \vspace{-4mm}
\end{figure}

\subsection{Results}
\vspace{-2mm}
\noindent\textbf{Lightweight decoder.}
We first evaluate the encoder--renderer configuration in \cref{tab:renderer_architecture}. With a DA3 encoder, our model achieves comparable quality to the VGGT-based, 12-block LagerNVS under the 6-view protocol: 29.40 versus 29.46\,dB PSNR. Under the Long-LRM evaluation protocol, our model improves PSNR by 0.62 and 1.47\,dB at 32 and 64 views, respectively, with corresponding improvements in SSIM and LPIPS. These results show that the proposed configuration maintains rendering quality with half the renderer depth.

\noindent\textbf{Comparison with prior methods.}
\Cref{tab:main_results} compares feed-forward methods at $256\times256$.
FlashLVSM improves PSNR over LagerNVS by 1.15, 3.32, 5.84, and 7.84~dB at 32, 64, 128, and 256 views, respectively. Both LaCT variants achieve higher PSNR at 32 and 64 views. At 128 and 256 views, \textit{FlashLVSM} outperforms both variants across all three quality metrics, exceeding LaCT$^{\ddagger}$ by 0.33 and 0.83~dB in PSNR. \textit{FlashLVSM} also achieves lower LPIPS than both variants at every view count. \Cref{fig:main_qualitative} shows a qualitative comparison. Additional qualitative results with 128 source views are provided in \cref{fig:qual_sup_256_1,fig:qual_sup_256_2}.

\noindent\textbf{Effect of grouped encoding and selection.}
Our dense variant jointly encodes all source views and passes all source tokens to the renderer. Our grouped variant encodes each group independently and retrieves one group per target. Before pruning and quantization, this change improves PSNR over dense rendering by 0.92,
2.34, 4.58, and 7.66~dB across the four settings. Adding PQ increases throughput from 109 to 188 FPS at a cost of 0.39--0.77~dB.

\noindent\textbf{Rendering scalability.}
As shown in \cref{fig:cost_comparison}, our fixed token budget largely decouples rendering cost from the number of input views. Renderer throughput, FLOPs, and peak rendering memory remain nearly constant, whereas LagerNVS becomes progressively more expensive. At 256 source views, \textit{FlashLVSM} achieves over $100\times$ higher rendering throughput while requiring only $1/110$ of the renderer FLOPs and $1/17$ of the peak rendering memory of LagerNVS. Grouped encoding also enables efficient scene preparation. As the number of source views increases from 32 to 256, encoding time grows approximately linearly from 0.96 to 6.99 seconds, while peak encoding memory increases from 6.2 to 7.9~GB (\cref{tab:grouped_cost}).

\subsection{Ablation studies}
We ablate each component and the design choices of our pruning strategy with grouped encoding under the 64-view setting.

\paragraph{Overall component ablation.}
We evaluate the contribution of each component in \cref{tab:component_ablation}. The dense 64-view baseline achieves 26.73 dB at 16 FPS. Grouped encoding reduces the decoder's input to six source views and, at the same time, improves quality to 29.07 dB at 109 FPS, since each group stays within the view count seen during training. Starting from this configuration, token pruning halves the token budget to the equivalent of three views and reaches 139 FPS with a 0.28 dB decrease to 28.79 dB. Mixed-precision quantization provides a complementary source of acceleration, reaching 162 FPS at 28.84 dB without token pruning. Combining both yields 188 FPS at 28.58 dB, a 0.49 dB drop that is close to the sum of the two individual drops. Since our renderer operates on a fixed source-token budget, its computation is bounded independently of the input-view count, yielding increasingly larger throughput gains over dense rendering.

\noindent\textbf{When and how much to prune source tokens.}
We evaluate the effect of the pruning location in \cref{tab:pruning_block}. Pruning before any renderer block ($l=0$) gives the highest throughput, since all subsequent blocks operate on the reduced token set, but causes a substantial quality drop to 23.46 dB. Allowing the first block to attend over all source tokens of the selected group before pruning improves PSNR to 28.52 dB, and extending this to the first two blocks raises it to 28.58 dB. Delaying pruning beyond this point provides little additional benefit, with block 3 achieving a similar 28.61 dB at lower throughput. Token pruning is therefore effective only after the early blocks have established informative target--source interactions, and we prune immediately before block 2. This also explains why a coarse selection stage is necessary. Token-level pruning allocates the budget more precisely across source views than view-level pruning does (\cref{fig:vis_mask}), but processing all source views through the early blocks is prohibitively expensive at long input sequences such as 256 views. Group selection therefore acts as a coarse pre-filter that bounds the number of tokens reaching them.

We next sweep the source-token keep ratio in \cref{tab:pruning_ratio}. As the keep ratio decreases, rendering throughput increases at the cost of reconstruction quality. Retaining 66.7\%, 50\%, and 25\% of the source tokens yields 28.75, 28.58, and 27.67 dB, respectively, as an expected quality--efficiency trade-off. At the same 50\% token budget, random pruning is 3.19 dB worse than our target-aware selection, showing that the benefit comes from identifying relevant source tokens rather than simply shortening the sequence without considering the target rendering view. We use a 50\% keep ratio by default as a balanced operating point between rendering quality and speed.

\section{Conclusion and Limitations}

\textit{FlashLVSM} keeps neural rendering computation constant with respect to the number of source views by retrieving one spatially local group per target and pruning tokens within that group. A six-block renderer and mixed-precision inference further reduce the cost of each target view. On DL3DV at $256\times256$, \textit{FlashLVSM} sustains 188 FPS while PSNR increases from 27.21 dB at 32 views to 30.42 dB at 256 views, without additional training. At 256 views, it is over 100$\times$ faster than LagerNVS with 110$\times$ fewer renderer FLOPs.

A single group may provide insufficient coverage in sparse or wide-baseline captures, and with few input views, methods that aggregate all views remain competitive. Independent encoding also limits interactions between groups, and switching groups may introduce inconsistencies along a camera trajectory. Group retrieval requires known camera poses, and both scoring cost and cache size grow with the number of views. The speedup from FP8 further depends on hardware and backend support. Future work could adapt group selection to target coverage and improve consistency across neighboring groups.
\bibliography{iclr2027_conference}
\bibliographystyle{iclr2027_conference}

\clearpage
\appendix
\FloatBarrier

\section{Additional Method Analysis}
\subsection{Grouped Source Encoding: Details and Cost}
\label{sec:grouped_details}

This section provides the details of grouped source encoding (\cref{sec:grouped_encoding}). Source features are constructed and cached independently for each local group, using the trained encoder and renderer without modification.

\paragraph{Grouping and normalization.}
Given $N$ source cameras, we form $G=\lceil N/K\rceil$ groups by balanced spatial clustering of the camera centers. Groups are initialized using farthest-point sampling and refined through Lloyd iterations with a capacity-constrained Hungarian assignment, where each group can contain at most $K$ distinct source views. When $N$ is not divisible by $K$, each source view is first assigned to exactly one group, and the remaining slots are filled by repeating views nearest to each incomplete group's centroid. For $K=6$ this duplicates 4, 2, 4, and 2 views at 32, 64, 128, and 256 input views, enlarging the feature cache by 12.5\%, 3.1\%, 3.1\%, and 0.8\%. Each group is then normalized as during training: its first view becomes the identity and camera translations are divided by $1.35$ times the largest distance from it (computed in FP64 for very short baselines). The encoder processes each group independently, so source tokens attend only to views within their group, and the cached tokens of each group live in that group's coordinate frame.

\paragraph{Group retrieval.}
For each target, we select the group minimizing the mean distance between the target camera center and the group's camera centers, transform the target pose into that group's normalized frame, and compute the target Pl\"ucker rays there. All $K$ views of the selected group are passed to the renderer.

\paragraph{Group size and token budget.}
With $K=6$, blocks 0--1 process $7{,}776$ source tokens and the remaining blocks $3{,}888$ after pruning, i.e., 6 and 3 view-equivalents. The renderer cost is independent of $N$, while encoding cost grows linearly with $N$ because attention in the encoder is restricted to each group.

\paragraph{Cost.}
\Cref{tab:grouped_cost} reports the cost of scene preparation and rendering. Ours is measured with token pruning and FP8 and includes the group selection cost (0.19\,ms). Because encoder attention is restricted to each group, encoding time grows linearly with the number of views, from 0.96\,s at 32 views to 6.99\,s at 256 views (about 28\,ms per view), while rendering stays at 5.3\,ms per view. For reference, LagerNVS at 64 views takes 5.08\,s to encode the scene and 144.67\,ms to render one view, so FlashLVSM encodes $2.9\times$ faster and renders $27\times$ faster. Since source features are encoded once and reused for every target view, the per-view saving dominates the total cost. Peak memory includes model weights (1.3--1.5\,GB for LaCT and 5.0\,GB for ours). The cached state of ours grows with the number of views and exceeds LaCT's fixed 324\,MiB beyond about 85 views.

\begin{table}[t]
\centering
\caption{Scene preparation and rendering cost at $256\times256$ on a single RTX 5090. Each cell reports LaCT / Ours. Encoding is the one-time cost of building the scene representation from all source views, and Rendering is the time per target view. Ours uses six-view groups with token pruning and FP8, and its rendering time includes group selection. Cache is the size of the stored scene representation in FP32.}
\label{tab:grouped_cost}
\small
\begin{tabular}{rcccc}
\toprule
Source views & Encoding (s) & Peak enc. memory (GB) & Rendering (ms) & Cache (MiB, FP32) \\
\midrule
32  & 0.30 / 0.96 & 3.4 / 6.2  & 6.9 / 5.3 & 324 / 137 \\
64  & 0.58 / 1.77 & 4.9 / 6.4  & 6.9 / 5.3 & 324 / 251 \\
128 & 1.14 / 3.57 & 7.9 / 6.9  & 6.9 / 5.3 & 324 / 501 \\
256 & 2.27 / 6.99 & 13.8 / 7.9 & 6.9 / 5.3 & 324 / 980 \\
\bottomrule
\end{tabular}
\end{table}

\subsection{Quantization Sensitivity of the First Renderer Block}
\label{sec:quant_sensitivity}
We keep the linear layers of the first renderer block in BF16 while quantizing blocks 1--5 to FP8. We analyze the sensitivity underlying this mixed-precision design through numerical perturbation analysis and block-wise FP8 quantization.

For each renderer block $l$, we add a random Gaussian perturbation $\delta x$ to either the target or source stream, normalized such that $\|\delta x\|_2 = \epsilon\|x\|_2$ and measure the resulting change in the rendered image. We define the perturbation gain as
\begin{equation}
G_l =
\frac{\|I_l^{\mathrm{pert}}-I^{\mathrm{clean}}\|_2}
{\|I^{\mathrm{clean}}\|_2}
\frac{1}{\epsilon},
\label{eq:perturbation_gain}
\end{equation}
where $I^{\mathrm{clean}}$ and $I_l^{\mathrm{pert}}$ denote the outputs without and with perturbation at block $l$, respectively. A gain larger than one indicates that the injected error is amplified by the remaining renderer, whereas a gain below one indicates attenuation.

As shown in \cref{tab:perturb}, the first renderer block is substantially more sensitive to numerical perturbations than the later blocks. At $\epsilon = 10^{-2}$, perturbing the target stream at block 0 gives a gain of 3.16, compared with 0.38, 0.38, 0.29, 0.22, and 0.18 for blocks 1--5, respectively. The source-conditioning stream shows the same ordering, with the largest gain at block 0 (0.365) and gains decreasing to 0.008 at block 5. This behavior is consistent across both perturbation magnitudes. The larger spread at blocks 0 and 1 arises because these blocks precede the pruning step before block 2, so a perturbation there can also change the set of retained source tokens. These results indicate that numerical errors introduced in the first renderer block propagate much more strongly to the final prediction, whereas perturbations introduced in later blocks are largely attenuated.

\begin{table}[t]
\centering
\caption{Sensitivity of renderer blocks to numerical perturbations at two perturbation magnitudes (64 source views, grouped encoding, token pruning). Perturbation gain measures the relative output change normalized by $\epsilon$; mean $\pm$ standard deviation over 6,192 target views. The renderer runs in FP32 for this analysis, so that the measured change is caused by the perturbation rather than by BF16 rounding.}
\label{tab:perturb}
\small
\begin{tabular}{ccccc}
\toprule
 & \multicolumn{2}{c}{$\epsilon = 10^{-4}$} & \multicolumn{2}{c}{$\epsilon = 10^{-2}$} \\
\cmidrule(lr){2-3}\cmidrule(lr){4-5}
Block & Target & Source & Target & Source \\
\midrule
0 & 1.523 $\pm$ 1.654 & 0.684 $\pm$ 1.328 & 3.155 $\pm$ 2.697 & 0.365 $\pm$ 0.205 \\
1 & 0.599 $\pm$ 1.087 & 0.548 $\pm$ 1.319 & 0.383 $\pm$ 0.151 & 0.275 $\pm$ 0.114 \\
2 & 0.384 $\pm$ 0.141 & 0.204 $\pm$ 0.068 & 0.384 $\pm$ 0.141 & 0.203 $\pm$ 0.068 \\
3 & 0.287 $\pm$ 0.100 & 0.146 $\pm$ 0.050 & 0.287 $\pm$ 0.100 & 0.146 $\pm$ 0.050 \\
4 & 0.217 $\pm$ 0.073 & 0.042 $\pm$ 0.012 & 0.217 $\pm$ 0.073 & 0.042 $\pm$ 0.012 \\
5 & 0.176 $\pm$ 0.052 & 0.008 $\pm$ 0.003 & 0.176 $\pm$ 0.052 & 0.008 $\pm$ 0.003 \\
\bottomrule
\end{tabular}
\end{table}

\paragraph{Block-wise FP8 quantization.} We next verify whether this sensitivity translates to actual FP8 degradation and the corresponding results are provided in~\cref{tab:blockwise_fp8}. We independently quantize the linear layers of each renderer block to FP8 while keeping all other blocks in BF16. Quantizing block 0 alone causes a 1.00~dB PSNR drop, whereas individually quantizing blocks 1--5 results in only 0.01--0.09~dB degradation. We further perform the complementary experiment by keeping one block in BF16 while quantizing all remaining blocks. Keeping block 0 in BF16 and quantizing blocks 1--5 limits the PSNR drop to only 0.21~dB. In contrast, keeping any of blocks 1--5 in BF16 while quantizing the remaining blocks still results in a 1.08--1.14~dB drop, close to the 1.15 dB degradation when all blocks are quantized.
These results are consistent with the perturbation analysis and identify block 0 as the primary source of FP8 sensitivity. We therefore retain the linear layers of block 0 in BF16 while executing those of blocks 1--5 in FP8.

\subsection{Mixed-Precision FP8 Attention}
\label{sec:fp8_attention}
On the RTX 5090 used for our evaluation, a highly optimized cuDNN BF16 attention path is available, whereas no comparably optimized native FP8 attention path is available. We therefore implement FP8 attention using Triton~\citep{triton}. For a controlled precision comparison, we additionally implement a BF16 counterpart using the same Triton kernel structure, tensor shapes, tiling strategy, and attention computation path. The Triton BF16 and FP8 variants therefore differ only in the low-precision matrix multiplications and the quantization/scaling operations required for FP8.

\paragraph{Attention-wise sensitivity.} We first analyze the sensitivity of each attention module by quantizing only that module to FP8 while keeping all remaining attention operations in BF16. As shown in \cref{tab:attn_module}, the degradation is highly concentrated in three modules. Quantizing the target cross-attention in block 2 reduces PSNR by 0.21~dB, while the target cross-attention in block 3 and the reconstruction cross-attention in block 0 each reduce it by 0.13~dB. In contrast, every other attention module causes at most 0.01~dB degradation, and 12 of them change PSNR by less than 0.01~dB. This strong variation motivates retaining only the three most sensitive modules in BF16.

\begin{table}[t]
\centering
\caption{Block-wise sensitivity to FP8 quantization (64 source views, grouped encoding, token pruning). The BF16 baseline achieves 28.79~dB. \#FP8 counts the number of FP8 linear layers. Left: only the indicated block is quantized to FP8. Right: all renderer blocks except the indicated block are quantized to FP8. $\Delta$PSNR is measured relative to the BF16 baseline.}
\label{tab:blockwise_fp8}
\small
\begin{tabular}{cccc}
\toprule
\multicolumn{4}{c}{Only block $l$ quantized} \\
\midrule
Block & \#FP8 & PSNR & $\Delta$PSNR \\
\midrule
0 & 16 & 27.79 & $-1.00$ \\
1 & 16 & 28.70 & $-0.09$ \\
2 & 16 & 28.75 & $-0.04$ \\
3 & 16 & 28.76 & $-0.03$ \\
4 & 16 & 28.78 & $-0.01$ \\
5 & 10 & 28.78 & $-0.01$ \\
\bottomrule
\end{tabular}
\hspace{2em}
\begin{tabular}{cccc}
\toprule
\multicolumn{4}{c}{All except block $l$ quantized} \\
\midrule
Block & \#FP8 & PSNR & $\Delta$PSNR \\
\midrule
0 & 75 & 28.58 & $-0.21$ \\
1 & 75 & 27.71 & $-1.08$ \\
2 & 75 & 27.67 & $-1.12$ \\
3 & 75 & 27.66 & $-1.13$ \\
4 & 75 & 27.65 & $-1.14$ \\
5 & 81 & 27.65 & $-1.14$ \\
\bottomrule
\end{tabular}
\end{table}

\begin{table}[t]
\centering
\caption{Module-wise sensitivity to FP8 attention (64 source views, grouped encoding, token pruning, FP8 linear layers outside block 0). Each row quantizes only the indicated attention module to FP8 while keeping all remaining attention modules in BF16. $\Delta$PSNR is measured relative to the all-BF16 attention baseline (28.58~dB). B$l$ denotes renderer block $l$. Cross-Attn$_{x}$ and Cross-Attn$_{rec}$ denote the target-from-source and source-from-target directions of our bidirectional cross-attention, respectively.}
\label{tab:attn_module}
\small
\begin{tabular}{lcc}
\toprule
Attention Module & PSNR & $\Delta$PSNR \\
\midrule
B2 Cross-Attn$_{x}$ & 28.37 & $-0.21$ \\
B3 Cross-Attn$_{x}$ & 28.45 & $-0.13$ \\
B0 Cross-Attn$_{rec}$ & 28.45 & $-0.13$ \\
B3 Self-Attn & 28.57 & $-0.01$ \\
B0 Cross-Attn$_{x}$ & 28.57 & $-0.01$ \\
Remaining 12 modules & $\approx$28.58 & 0.00 \\
\bottomrule
\end{tabular}
\end{table}

\paragraph{Sensitivity-aware FP8 attention.} Based on the sensitivity analysis, we retain the three most sensitive attention modules in BF16 and execute all remaining attention modules in FP8. \Cref{tab:attn_mixed} compares this mixed-precision configuration with all-FP8 attention, the Triton BF16 variant, and the optimized cuDNN BF16 baseline. Quantizing all attention modules to FP8 causes a 0.52~dB PSNR drop, whereas retaining only the three sensitive modules in BF16 reduces the degradation to 0.05~dB. The mixed configuration also improves SSIM from 0.883 to 0.893 and LPIPS from 0.084 to 0.080 compared with all-FP8 attention. Within the controlled Triton implementation, mixed-precision FP8 increases throughput from 180 to 193 FPS over BF16 while largely preserving reconstruction quality, demonstrating that FP8 attention is viable when sensitive modules are selectively protected. Compared with the optimized cuDNN BF16 attention path (191 FPS), however, the gain is about 1\%, which is within the run-to-run variation of our measurements, and quantizing all attention modules reaches 196 FPS only at a 0.52 dB PSNR drop. We therefore retain cuDNN BF16 attention in the final model. This result reflects the currently available backend rather than an inherent limitation of FP8 attention.

\begin{table}[t]
\centering
\caption{Effect of sensitivity-aware mixed-precision FP8 attention (64 source views, grouped encoding, token pruning, FP8 linear layers outside block 0). All FP8 quantizes all attention modules, while Mixed FP8 retains the three most sensitive modules in BF16. $\Delta$PSNR is measured relative to the cuDNN BF16 baseline. Triton BF16 serves as a control using the same Triton attention implementation without FP8 quantization. Measured in a separate session; the cuDNN BF16 configuration is the full model (188 FPS in main paper).}
\label{tab:attn_mixed}
\small
\begin{tabular}{lccccc}
\toprule
Attention & PSNR & $\Delta$PSNR & SSIM & LPIPS & FPS \\
\midrule
cuDNN BF16 & 28.58 & -- & 0.894 & 0.079 & 191 \\
Triton BF16 & 28.59 & $+0.01$ & 0.894 & 0.079 & 180 \\
All FP8 & 28.06 & $-0.52$ & 0.883 & 0.084 & 196 \\
Mixed FP8 & 28.53 & $-0.05$ & 0.893 & 0.080 & 193 \\
\bottomrule
\end{tabular}
\end{table}

\subsection{Choice of Quantization Format}

\begin{table}[t]
\centering
\caption{Comparison of low-precision numerical formats (64 source views, grouped encoding, token pruning, block 0 in BF16). W and A denote the formats used for Linear-layer weights and activations, respectively. $\Delta$PSNR is measured relative to our E4M3/E4M3 configuration. $^\dagger$ denotes fake quantization, as E5M2-weight GEMMs are not supported by our native \texttt{torch.\_scaled\_mm} inference path.}
\label{tab:formats}
\small
\begin{tabular}{ccccccc}
\toprule
W & A & Scaling & PSNR & $\Delta$PSNR & SSIM & LPIPS \\
\midrule
BF16 & BF16 & -- & 28.79 & $+0.21$ & 0.898 & 0.076 \\
E4M3 & E4M3 & Row & 28.58 & -- & 0.894 & 0.079 \\
INT8 & INT8 & Row & 28.46 & $-0.12$ & 0.891 & 0.085 \\
E4M3 & E5M2 & Row & 28.15 & $-0.43$ & 0.886 & 0.087 \\
E5M2$^\dagger$ & E4M3 & Row & 28.39 & $-0.19$ & 0.890 & 0.082 \\
E5M2$^\dagger$ & E5M2 & Row & 27.97 & $-0.61$ & 0.882 & 0.090 \\
INT8 & INT8 & Tensor & 20.51 & $-8.07$ & 0.625 & 0.194 \\
\bottomrule
\end{tabular}
\end{table}

We compare alternative 8-bit numerical formats in \cref{tab:formats}. Our E4M3/E4M3 configuration achieves 28.58~dB, while replacing E4M3 activations with E5M2 reduces PSNR by 0.43~dB. Although E5M2 provides a wider dynamic range through additional exponent bits, its lower mantissa precision results in coarser representation within a given exponent range. Under our fine-grained scaling scheme, where each quantization group spans a relatively limited numerical range, this additional dynamic range provides little benefit and preserving finer local precision is more important. Consistent with this observation, fine-grained INT8 remains competitive at 28.46~dB despite having no floating-point exponent or mantissa, as its uniformly spaced quantization levels can represent values densely within each locally scaled range. In contrast, tensor-wise INT8 drops substantially to 20.51~dB, further demonstrating that the effectiveness of INT8 relies on sufficiently fine-grained scaling. We additionally evaluate E5M2 weights using fake quantization, since E5M2-weight GEMMs are not supported by our native \texttt{torch.\_scaled\_mm} inference path. These variants also perform worse than E4M3/E4M3. Overall, the results suggest that fine-grained local precision is more important than a large representable dynamic range for our renderer, motivating our use of E4M3 with per-output-channel weight scaling and per-token activation scaling.

\section{Additional Experimental results}

\subsection{Results at Higher Resolution}
\label{sec:hr_results}
We evaluate our method at $512\times512$ with a target patch size of 16. As shown in \cref{tab:hr_results}, the overall trend is consistent with the $256\times256$ results. LagerNVS exhibits decreasing reconstruction quality as the number of source views increases, while our jointly encoded variant also degrades beyond 64 views. In contrast, grouped encoding consistently improves PSNR from 25.51~dB at 32 views to 28.20~dB at 256 views. With token pruning and FP8 quantization, \textit{FlashLVSM} outperforms LagerNVS by 0.89, 2.66, 4.62, and 6.11~dB at 32, 64, 128, and 256 views, respectively, at a cost of 0.32--0.61~dB relative to grouped encoding alone. Rendering throughput remains 183 FPS across all view counts, while LagerNVS decreases from 13.3 to 1.7 FPS.

\begin{table}[h]
\centering
\caption{Comparison at $512\times512$ with target patch size 16. FPS is measured on an RTX 5090.}
\label{tab:hr_results}
\resizebox{\linewidth}{!}{
\begin{tabular}{l|cccc|cccc|cccc|cccc}
\toprule
 & \multicolumn{4}{c|}{32 views} & \multicolumn{4}{c|}{64 views} & \multicolumn{4}{c|}{128 views} & \multicolumn{4}{c}{256 views} \\
Method & PSNR$\uparrow$ & SSIM$\uparrow$ & LPIPS$\downarrow$ & FPS$\uparrow$ & PSNR$\uparrow$ & SSIM$\uparrow$ & LPIPS$\downarrow$ & FPS$\uparrow$ & PSNR$\uparrow$ & SSIM$\uparrow$ & LPIPS$\downarrow$ & FPS$\uparrow$ & PSNR$\uparrow$ & SSIM$\uparrow$ & LPIPS$\downarrow$ & FPS$\uparrow$ \\
\midrule
LagerNVS            & 24.30 & 0.755 & 0.195 & 13.3 & 23.59 & 0.720 & 0.202 & 6.9 & 22.51 & 0.673 & 0.229 & 3.5 & 21.48 & 0.639 & 0.254 & 1.7 \\
Ours w/o GE, PQ      & 24.70 & 0.764 & 0.202 & 31.0 & 24.76 & 0.755 & 0.200 & 15.7 & 23.98 & 0.717 & 0.220 & 8.0 & 22.13 & 0.659 & 0.250 & 4.0 \\
Ours w/o PQ      & 25.51 & 0.801 & 0.187 & 107 & 26.65 & 0.828 & 0.164 & 107 & 27.63 & 0.848 & 0.147 & 107 & 28.20 & 0.860 & 0.138 & 107 \\
Ours & 25.19 & 0.790 & 0.197 & 183 & 26.25 & 0.816 & 0.175 & 183 & 27.13 & 0.834 & 0.159 & 183 & 27.59 & 0.844 & 0.152 & 183 \\
\bottomrule
\end{tabular}}
\end{table}

\subsection{Rendering at $512\times512$ with Patch Size 8}
\label{sec:hr_p8}
We evaluate \textit{FlashLVSM}, LagerNVS, and LaCT at $512\times512$ with a target patch size of 8. LagerNVS and LaCT use their released 512-resolution checkpoints. We fine-tune our 256-resolution model at $512\times512$ with 2 to 6 source views for 50K iterations using a batch size of 6.

\begin{figure}[t]
    \centering
    \includegraphics[width=1.0\linewidth]{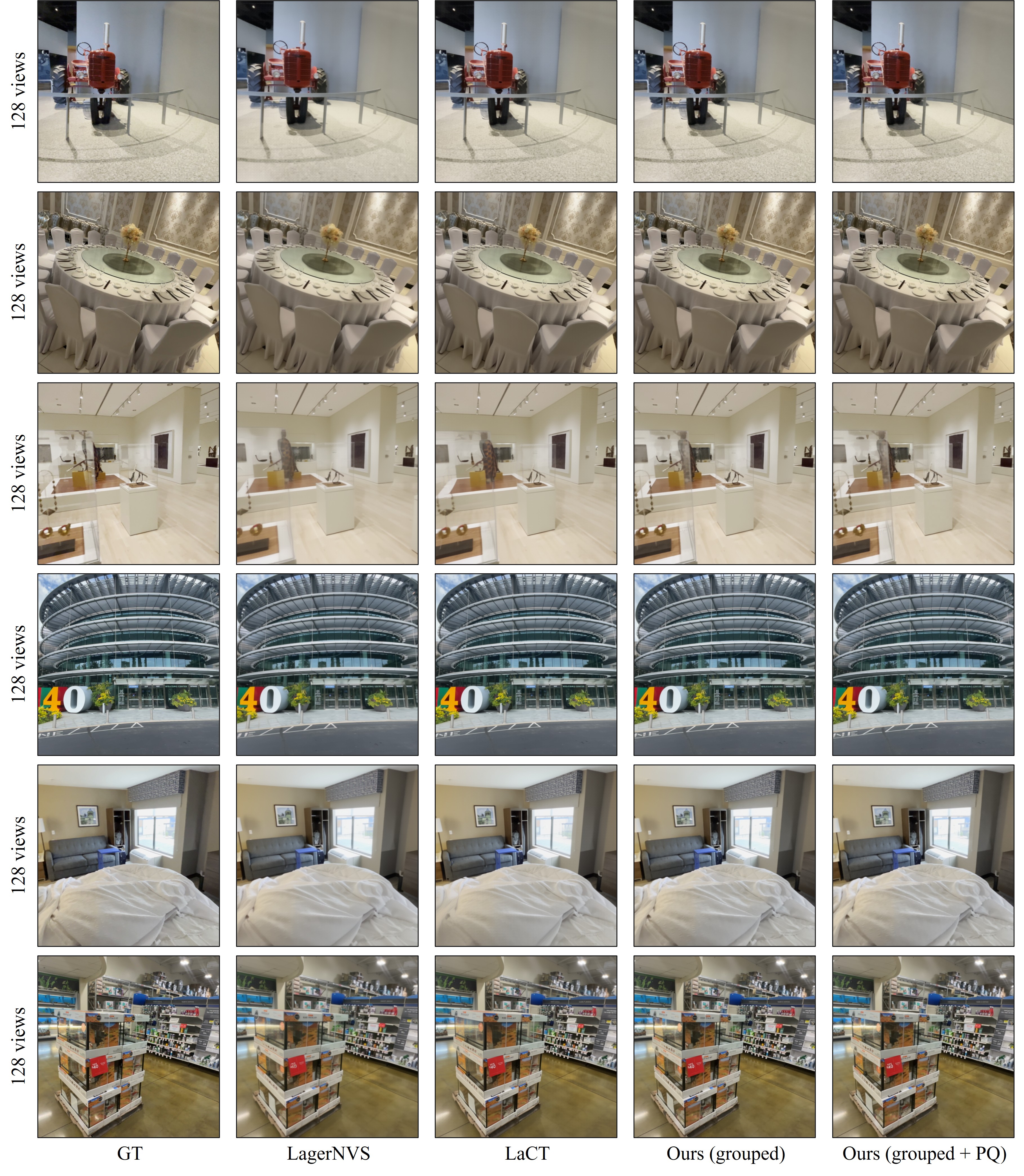}
    \caption{
    {Additional qualitative results at $512\times512$ resolution with target patch size 8.}
    }
    \label{fig:qual_sup_512_1}
\end{figure}

\begin{figure}[t]
    \centering
    \includegraphics[width=1.0\linewidth]{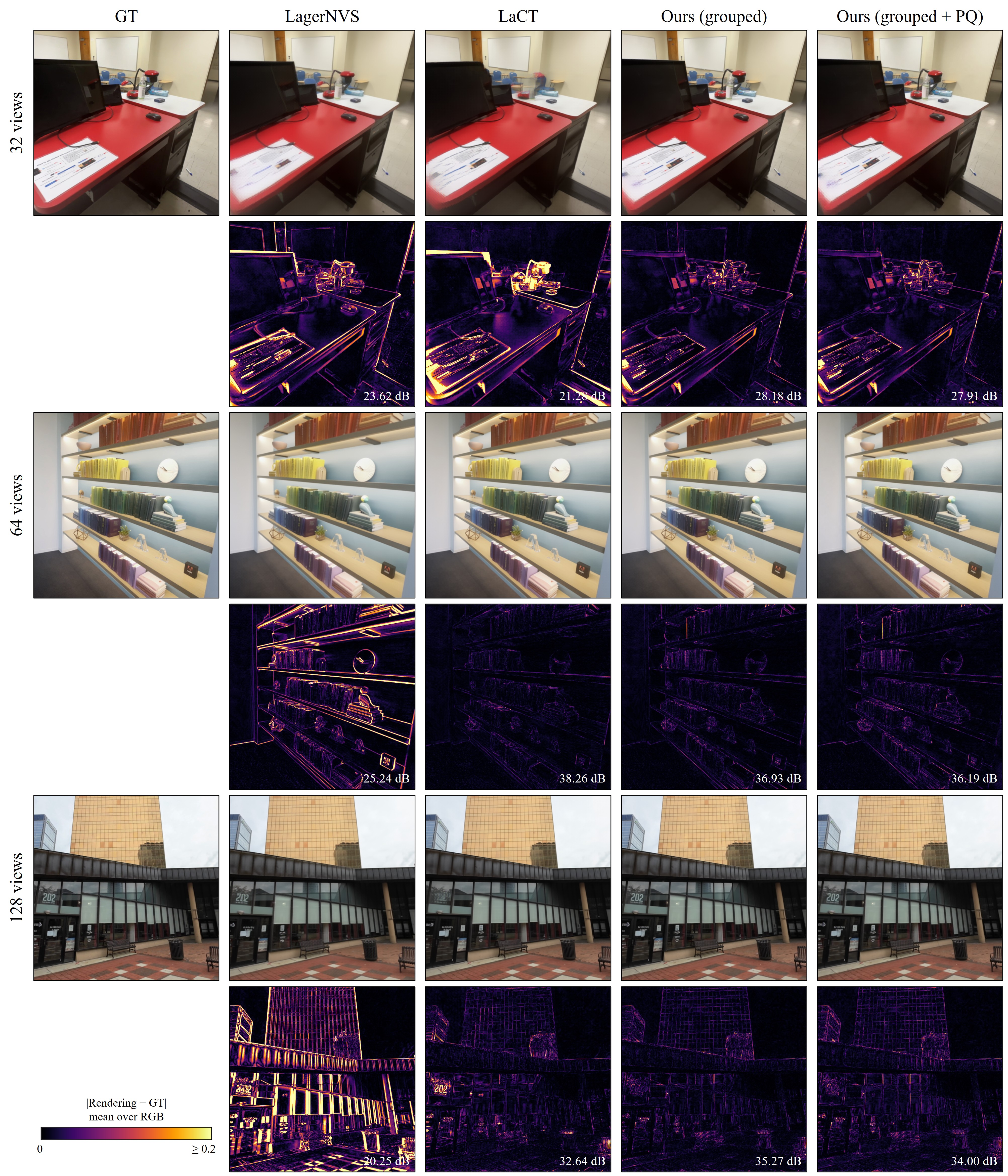}
    \caption{
    Qualitative comparisons and error maps at $512\times512$ with 32, 64, and 128 source views. Error maps visualize the mean absolute RGB difference from the ground truth. Per-image PSNR is shown at the bottom right of each error map.
    }
    \label{fig:qual_sup_512_error}
\end{figure}

\paragraph{Reconstruction quality.}
\Cref{tab:512_p8_quality} reports the reconstruction quality at $512\times512$.
Our grouped variant without PQ improves from 26.24~dB at 32 views to 29.13~dB at 256 views, outperforming LagerNVS by 2.66, 4.40, 7.60, and 10.52~dB across the four settings. Applying token pruning and FP8 quantization reduces PSNR by 0.29--0.58~dB. Compared with LaCT, \textit{FlashLVSM} achieves lower LPIPS at every view count and comparable PSNR at 128 views. At 256 views, \textit{FlashLVSM} achieves 28.55~dB, exceeding LagerNVS and LaCT by 9.94 and 0.25~dB, respectively, while also achieving higher SSIM and lower LPIPS than both methods. Qualitative comparisons are shown in \cref{fig:qual_sup_512_1}, and \cref{fig:qual_sup_512_error} additionally visualizes per-pixel error maps.

\paragraph{Rendering speed.}
\Cref{tab:renderspeed512} reports a renderer microbenchmark on an RTX 5090. Timing includes group retrieval and token gathering but excludes one-time source encoding. The full configuration maintains approximately 78 FPS regardless of the number of views, 10.9–39.7$\times$ higher than LagerNVS over 32–128 views and 79$\times$ at 256 views.

\begin{table}[!htbp]
\centering
\caption{Reconstruction quality at $512\times512$ with patch size 8. Evaluation uses 140 scenes at 32--128 views and 139 at 256 views.}
\label{tab:512_p8_quality}
\resizebox{\linewidth}{!}{%
\begin{tabular}{l ccc ccc ccc ccc}
\toprule
& \multicolumn{3}{c}{32 views} & \multicolumn{3}{c}{64 views} & \multicolumn{3}{c}{128 views} & \multicolumn{3}{c}{256 views} \\
\cmidrule(lr){2-4}\cmidrule(lr){5-7}\cmidrule(lr){8-10}\cmidrule(lr){11-13}
Method & PSNR$\uparrow$ & SSIM$\uparrow$ & LPIPS$\downarrow$ & PSNR$\uparrow$ & SSIM$\uparrow$ & LPIPS$\downarrow$ & PSNR$\uparrow$ & SSIM$\uparrow$ & LPIPS$\downarrow$ & PSNR$\uparrow$ & SSIM$\uparrow$ & LPIPS$\downarrow$ \\
\midrule
LagerNVS & 23.58 & 0.728 & 0.209 & 23.02 & 0.705 & 0.209 & 20.95 & 0.634 & 0.247 & 18.61 & 0.551 & 0.313 \\
\midrule
LaCT & 26.76 & 0.833 & 0.174 & 27.81 & 0.847 & 0.163 & 28.14 & 0.848 & 0.161 & 28.30 & 0.850 & 0.159 \\
\midrule
Ours (grouped)      & 26.24 & 0.830 & 0.155 & 27.42 & 0.855 & 0.132 & 28.55 & 0.875 & 0.114 & 29.13 & 0.885 & 0.106 \\
Ours (grouped + PQ) & 25.95 & 0.820 & 0.164 & 27.08 & 0.845 & 0.141 & 28.10 & 0.864 & 0.125 & 28.55 & 0.873 & 0.117 \\
\bottomrule
\end{tabular}}
\end{table}

\begin{table}[!htbp]
\centering
\caption{Renderer throughput (FPS$\uparrow$) at $512\times512$
with patch size 8 on an RTX 5090. GE and PQ denote grouped encoding and token pruning with FP8 quantization, respectively.}
\label{tab:renderspeed512}
\small
\begin{tabular}{lcccc}
\toprule
Method & 32 views & 64 views & 128 views & 256 views \\
\midrule
LagerNVS          & 7.2  & 3.8  & 2.0 & 1.0 \\
\midrule
Ours w/o GE, PQ      & 16.2 & 8.5  & 4.4 & 2.2 \\
\quad + GE        & 50.7 & 50.8 & 50.7 & 50.7 \\
\quad + GE + PQ   & \textbf{78.0} & \textbf{77.9} & \textbf{78.1} & \textbf{78.0} \\
\bottomrule
\end{tabular}
\end{table}

\begin{figure}[t]
    \centering
    \includegraphics[width=1.0\linewidth]{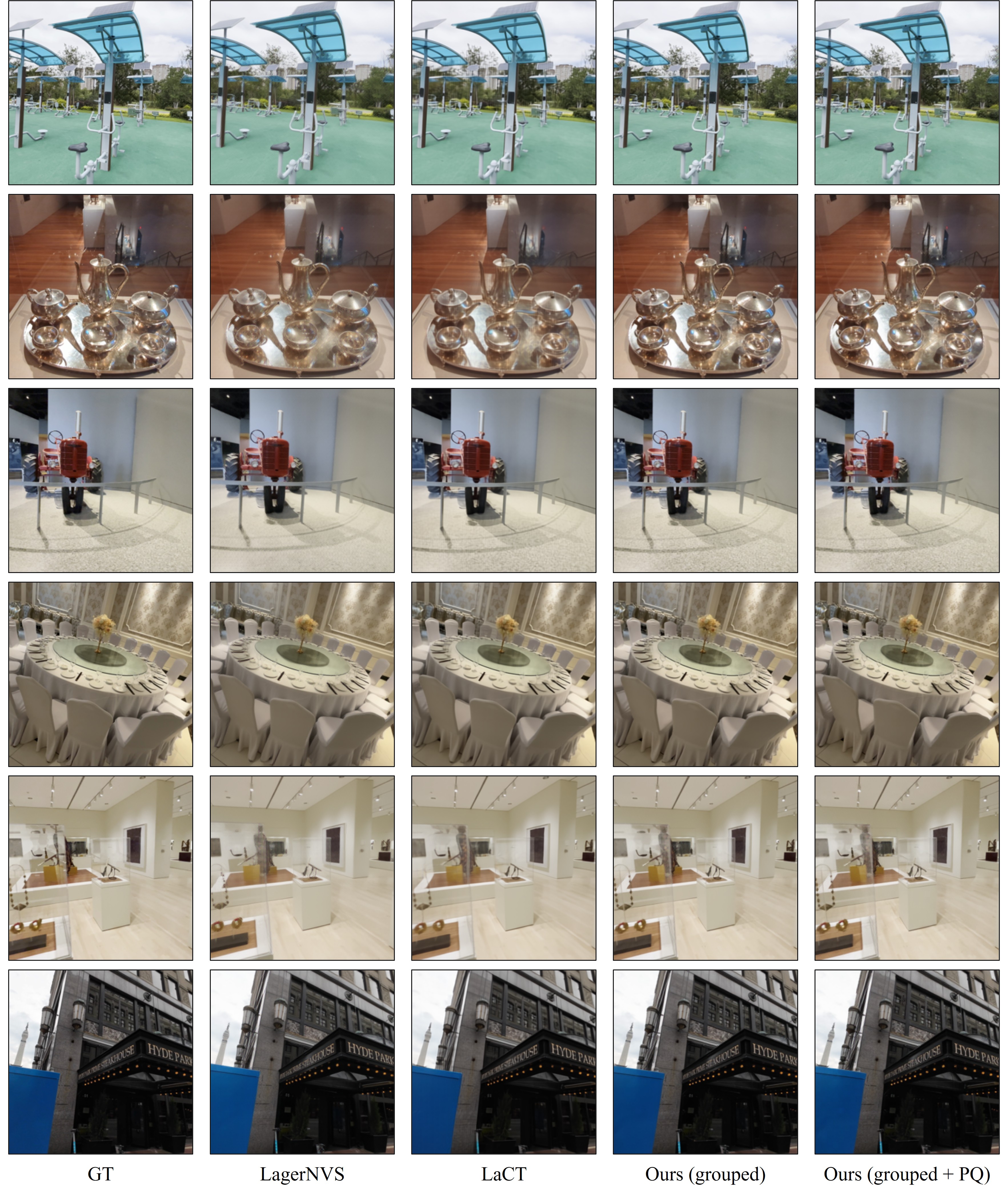}
    \caption{
    Additional qualitative results at $256\times256$ with 128 source views.
    }
    \label{fig:qual_sup_256_1}
\end{figure}

\begin{figure}[t]
    \centering
    \includegraphics[width=1.0\linewidth]{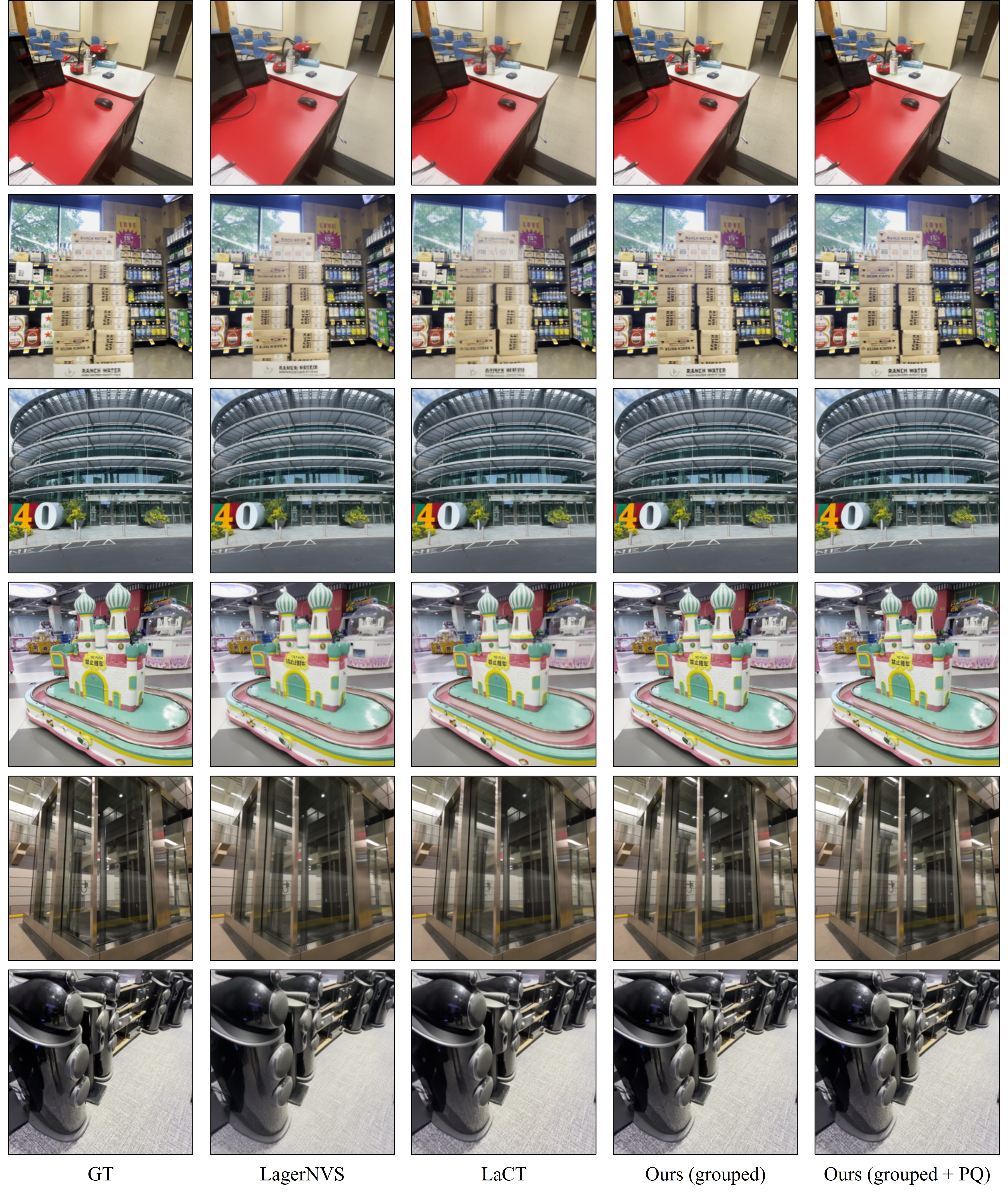}
    \caption{
    Additional qualitative results at $256\times256$ with 128 source views. 
    }
    \label{fig:qual_sup_256_2}
\end{figure}

\end{document}

%% file: math_commands.tex
\usepackage{amsmath,amsfonts,bm}

\def\eqref#1{equation~\ref{#1}}
\def\1{\bm{1}}

\DeclareMathAlphabet{\mathsfit}{\encodingdefault}{\sfdefault}{m}{sl}
\SetMathAlphabet{\mathsfit}{bold}{\encodingdefault}{\sfdefault}{bx}{n}